\documentclass{article}
\usepackage{graphicx}

\usepackage{nac_preprint}
\usepackage[utf8]{inputenc} % allow utf-8 input
\usepackage[T1]{fontenc}    % use 8-bit T1 fonts
\usepackage{hyperref}       % hyperlinks
\usepackage{url}            % simple URL typesetting
\usepackage{booktabs}       % professional-quality tables
\usepackage{amsfonts}       % blackboard math symbols
\usepackage{nicefrac}       % compact symbols for 1/2, etc.
\usepackage{microtype}      % microtypography

\usepackage{booktabs} % For formal tables
\usepackage{subcaption}
\usepackage{amsmath}
\usepackage{amssymb}
\usepackage{cleveref}
\usepackage{mathtools}
\usepackage[toc,page]{appendix}
\usepackage{enumitem}
\usepackage{graphics}
\usepackage{graphicx}
\usepackage{xcolor, colortbl}
\usepackage[export]{adjustbox}
\usepackage{algorithm}
\usepackage{algorithmicx}
\usepackage{multicol}
\usepackage{algpseudocode}
\usepackage[inkscapelatex=false]{svg} % For using svg
\usepackage{amsthm}

\definecolor{LightCyan}{rgb}{0.88,1,1}
\definecolor{LightOrange}{rgb}{1,0.76,0.86}

\algnewcommand{\LineComment}[1]{\State \(//\) #1}
\algnewcommand{\RLineComment}[1]{\State \(\triangleright\) #1}
\newlength{\algrhswidth}
\usepackage{bm}
\usepackage{multirow}
 
\usepackage{wrapfig}

\usepackage{etoolbox}
\usepackage{tikz}
\usetikzlibrary{tikzmark}
\usetikzlibrary{calc}

\errorcontextlines\maxdimen

\newcommand{\ALGtikzmarkcolor}{black}% customise this, if you want
\newcommand{\ALGtikzmarkextraindent}{4pt}% customise this, if you want
\newcommand{\ALGtikzmarkverticaloffsetstart}{-.5ex}% customise this, if you want
\newcommand{\ALGtikzmarkverticaloffsetend}{-.5ex}% customise this, if you want
\makeatletter
\newcounter{ALG@tikzmark@tempcnta} 

\newcommand\ALG@tikzmark@start{%
    \global\let\ALG@tikzmark@last\ALG@tikzmark@starttext%
    \expandafter\edef\csname ALG@tikzmark@\theALG@nested\endcsname{\theALG@tikzmark@tempcnta}%
    \tikzmark{ALG@tikzmark@start@\csname ALG@tikzmark@\theALG@nested\endcsname}%
    \addtocounter{ALG@tikzmark@tempcnta}{1}%
}

\def\ALG@tikzmark@starttext{start}
\newcommand\ALG@tikzmark@end{%
    \ifx\ALG@tikzmark@last\ALG@tikzmark@starttext
    \else
        \tikzmark{ALG@tikzmark@end@\csname ALG@tikzmark@\theALG@nested\endcsname}%
        \tikz[overlay,remember picture] \draw[\ALGtikzmarkcolor] let \p{S}=($(pic cs:ALG@tikzmark@start@\csname ALG@tikzmark@\theALG@nested\endcsname)+(\ALGtikzmarkextraindent,\ALGtikzmarkverticaloffsetstart)$), \p{E}=($(pic cs:ALG@tikzmark@end@\csname ALG@tikzmark@\theALG@nested\endcsname)+(\ALGtikzmarkextraindent,\ALGtikzmarkverticaloffsetend)$) in (\x{S},\y{S})--(\x{S},\y{E});%
    \fi
    \gdef\ALG@tikzmark@last{end}%
}

\apptocmd{\ALG@beginblock}{\ALG@tikzmark@start}{}{\errmessage{failed to patch}}
\pretocmd{\ALG@endblock}{\ALG@tikzmark@end}{}{\errmessage{failed to patch}}
\makeatother
\title{Spiking Encoder-Only Active Inference: \\Dynamic Control through Neuromorphic Joint-Embedding Learning}

\author{%
Viet Dung Nguyen\\
Rochester Institute of Technology \\
Rochester, New York, USA \\
\texttt{vn1747@rit.edu}
\And
Alexander Ororbia \\
Rochester Institute of Technology \\
Rochester, New York, USA \\
\texttt{ago@cs.rit.edu}
}

\begin{document}

\setlength{\abovedisplayskip}{0.065cm}
\setlength{\belowdisplayskip}{0pt}

\maketitle

\begin{abstract}

In this work, we develop and study a novel instantiation of active inference in the context of neuromorphic computing; concretely, we propose the framework for what we call \emph{spiking active inference} (Sp-AIF). Our computational formulation provides an important starting point for how to design an effective, more neurobiologically-plausible cognitive control system purely in the context of pulse-based transmission. 
Utilizing modern practical modeling tools from  spiking neural networks and self-supervised learning, we demonstrate, using surrogate gradient-descent, how an active inference neuronal circuit can adapt from the ground-up, without model-transfer or distillation, i.e., it learns and conducts inference purely through spike trains while balancing the core dual objectives of epistemic foraging (an information gain-based form of intelligence exploration) and a prior preference (to provide an instrumental task-specific signal). 
Notably, we also develop our Sp-AIF framework to focus on self-supervised, encoder-only (joint-embedding) centric learning -- this means that our active inference circuit does not require learning a generative (decoder) model of raw sensory input and instead focuses on extracting high-level, parsimonious features that support (world) model-based reinforcement learning. 
We examine the efficacy of Sp-AIF on the Mujoco physics simulation platform, which includes varied robotic control tasks.

\end{abstract}

\section{Introduction}
\label{sec:intro}

% Viet: talk about the context around the problem: maybe talk about why we are doing active inference as perception and action. Maybe also talk about how robots needs edge deployment
Active inference posits that, in effect, an agent seeks to maintain its homeostasis while balancing between exploitation and exploration. This is done by both satisfying a prior preference distribution as well as seeking to improve information gain or reducing `surprisal; through an epistemic quantity~\cite{Friston2006FEPBrain}. 
Typically, an active inference (AIF) cognitive-control system learns by continuously predicting  the future while making observations of its eco-niche; ultimately, this agent dynamically corrects its own internal representation as it collects more evidence of its world. These representations, or the belief(s) over the state of the world, aid the agent in optimizing its policy (or action-planning) accuracy and achieve high task success rate. As a result, AIF, in tandem with other model-based reinforcement learning (RL) paradigms, offers suitable tools for deployment on edge devices and usage in physical (neuro)robot systems and in neuroscience-informed artificial intelligence (NeuroAI) \cite{zador2026neuroai} applications in general. 

% Talk about the problem / gap: large model has a lot of parameters and cost computes
However, most modern (deep learning-based) frameworks heavily utilize dense matrix multiplication which is computationally expensive, especially when deployed on the edge and in physical artificial intelligence (AI) environments, such as in the case of robotic control; here, robots are (resource-)constrained and limited in terms of compute. At every control step, an AIF agent deployed on the robot must predict and update its internal representation(s) based on its  surroundings/world and, finally, make use of these representations in order to infer an optimal control policy. In conventional architectures, performing dense matrix-vector multiplications (as well as other linear algebraic operations) across deep neural network layers imposes heavy computational overhead and a memory-wall bottleneck \cite{wulf1995hitting,horowitz20141,Ororbia2024MortalComputation}; here, frequent data fetching dominates inference latency and energy consumption. 
Although modeling optimizations, such as quantization~\cite{Jacob2018Quantization} and pruning~\cite{Han2015Pruning} help in reducing the cost per inference time step, they still do not avoid the need for dense linear algebraic/matrix multiplication operations. %improve the dense matrix multiplication situation.

% Talk about spiking neural network and current problem of snn deployment
To address the challenges above, spiking neural networks (SNNs) offer a promising pathway based on sparse computation and through cross-layer information transmission in terms of discrete spike trains. This format greatly aids in reducing the degree of dense computation required based on the amount of spike pulses. Furthermore, an SNN can be implemented on existing low-power neuromorphic processors such as the Loihi chip~\cite{orchard2021efficient}. Existing modern-day AIF models are primarily built with deep neural networks with dense computation; as a result, an open question largely remains: \emph{can effective belief updating and free energy optimization be instantiated computed in terms of pure, temporally dense yet spatially sparse spike trains?} 
Furthermore, SNNs are generally applied to supervised and (unsupervised/supervised) static perception tasks. When it comes to their application to model-based RL, there are particular barriers. Firstly, a state distribution represented in terms of spikes has not been greatly studied and it is unclear how to leverage them effectively for cognitive-control. Next, learning stable recurrent dynamics over spikes proves to be quite difficult. Finally, utilizing the learned sparse representations of a state distribution for policy inference %is not widely studied~\cite{} 
remains under-explored and, for cases where SNNs have been built for RL, the scale and flexibility remains limited to constrained, simpler tasks \cite{florian2007reinforcement} or rely on model-transfer and quantization \cite{castagnetti2023trainable}.

% Viet: talk about the solution that we are bringing here to sholve the problem. And then the contributions
In this work, to facilitate model-based RL in terms of spike-based computation and state distributions, we formulate what we call \emph{spiking active inference} (Sp-AIF), a framework where all modules and neuronal layers communicate with one another through discrete pulse values (i.e., spikes), including both latent state representations and observation encoding. Specifically, we make the following contributions:
\begin{itemize}[noitemsep, topsep=2pt]
    \item We formulate spiking behavior and information processing in terms of active inference process theory, including observation encoding, latent state distribution representation(s), recurrent information processing, and policy optimization. 
    % ways we are doing barlow-style on spiking aif
    % \item We notably formulate the underlying generative model of active inference by proposing a spiking encoder-only model, improving the active inference agent's model and task efficiency, making it further suitable for neuromorphic instantation.
    % methods of adding ema target, similar to jepa
    \item We formulate and design our spiking encoder-only generative circuit as a joint-embedding architecture and learning process, which helps stabilize the latent representation of the spiking posterior distribution, making it further suitable for neuromorphic instantiation.
    % our new spike rate regularization loss
    \item We introduce a spike-regularization objective to further improve our agent model's computational stability within a deep active inference paradigm.
\end{itemize}
Empirically, our results demonstrate that our proposed Sp-AIF agent can be deployed on Mujoco robotic benchmarks and is capable of solving multiple robotic control tasks efficiently.

\section{Related Work}
\label{sec:related_work}

Agent-environment interaction has been actively studied in reinforcement learning (RL)~\cite{Sutton2018RLBook} and active inference (AIF) process theory~\cite{Friston2006FEPBrain}. RL investigates the fundamental interactions between agents and the environments under the form of discrete Markovian time-steps. On the other hand, AIF research studies how an agent optimizes its internal model of the world and use such representations to interact optimally with a niche, all the while balancing exploration and exploitation.

\subsection{Reinforcement Learning}
\label{sec:reinforcement_learning}

In this work, our agents ``live'' in an environment where they only observe through a vision sensor in 2D image form (only a part of the whole system). This means that we will treat our AIF agents as operating on partially-observed Markov decision processes (POMDPs), where all environmental states are hidden from the agent. 
Formally, the interaction between the agent and the environment can be written as a series of discrete transitions in tuple form: $\mathcal{M} = (\mathcal{S}, \mathcal{A}, p, r, \mathbf{O}, E)$. A POMDP describes the state space $\mathcal{S}$, the action space $\mathcal{A}$, the hidden state transition function $p(s_t | s_{t-1}, a_{t-1}): \mathcal{S} \times \mathcal{A} \rightarrow \mathcal{S}$, with $s_t, s_{t-1} \in \mathcal{S}$ and $a_{t-1} \in \mathcal{A}$, the reward function $r: \mathcal{S} \times \mathcal{A} \rightarrow \mathbb{R}$. Finally, a POMDP describes the observation space $\mathcal{O}$ as well as an emission function $E(o_t | s_t): \mathcal{S} \rightarrow \mathcal{O}$, where $o_t \in \mathcal{O}$ and $s_t \in \mathcal{S}$.

% model-based reinforcement learning + world models
Recently, model-based RL has been actively developed through the introduction of generative world models~\cite{Ha2018WorldModel, Hafner2025DreamerV3}. In general, with the ability to learn environmental dynamics through variational inference~\cite{Kingma2014VAE} (and separately from policy optimization), model-based RL often yields higher sample efficiency as compared to model-free RL, where a policy must learn how to map observations directly to actions. Popular work in model-based RL and world modeling studies how an agent learns the environmental dynamics purely from observation and continuously corrects its maintained state distribution (which represents the agent's eco-niche). These include the Dreamer series~\cite{Hafner2020DreamerV1, Hafner2021DreamerV2, Hafner2025DreamerV3}, temporal difference model predictive control (TDMPC)~\cite{Hansen2022TDMPC, Hansen2024TDMPC2}, DayDreamer~\cite{Wu2023DayDreamer}, diffusion world models~\cite{Zhang2023STORM, Alonso2024DiffusionWorldModel}, plan-to-explore~\cite{SekarPlan2Explore}, and JEPA world models~\cite{Garrido2024IWMJEPAIWM, Assran2025VJEPA2WM}.

\subsection{Deep Active Inference}
\label{sec:deep_aif}

% general active infernece 
Active inference (AIF) centers around a mathematical process theory that investigates how an agent understands its ``lived world''~\cite{Friston2015Epistemic}. In particular, within the context of AIF process theory, biological systems seek to minimize quantities known as variational free energy (VFE)~\cite{Friston2006FEPBrain,Friston2013LifeAsWeKnowIt,Ororbia2024MortalComputation}:
\begin{equation}
\begin{aligned}
    F = \mathbb{E}_{q(s)} \left[ \ln q(s) - \ln p(o, s) \right] = \text{D}_\text{KL} \left[ q(s) \parallel p(s) \right] - \mathbb{E}_{q(s)} \left[ \ln  p(o \mid s) \right]
\end{aligned}
\end{equation}
where $q(s)$ and $p(s)$ are the posterior and prior, respectively, upon observation. The variational free energy (VFE) is derived into a complexity quantity $\text{D}_\text{KL} \left[ q(s) \parallel p(s) \right]$ as well as an accuracy quantity $\mathbb{E}_{q(s)} \left[ \ln  p(o \mid s) \right]$. Usefully, the minimization of this VFE extends to action planning: an agent must choose actions so as to minimize future surprise and maintain homeostasis. The specific quantity that the agent seeks to minimize is the expected free energy (EFE)~\cite{Friston2010FEP}, and is formulated as follows:
\begin{equation}
\begin{aligned}
    G(\pi) = \mathbb{E}_{q(o, s, \theta \mid \pi)} \left[ \ln q(s, \theta \mid \pi) - \ln p (o, s, \theta \mid \pi )\right]
\end{aligned}
\end{equation}
where $\theta$ contains the model parameters, $\pi$ is the agent's planned action sequence, $q(s, \theta \mid \pi)$ is the approximate posterior over state $s$ and model parameters $\theta$. On the other hand, $p(o, s, \theta \mid \pi)$ is the model's prediction of observation $o$, state $s$, and model parameters $\theta$, given a particular action (plan) sequence $\pi$. 

%  deep active inference
Since traditional AIF assumes that we have full control over the state space, which is often not the case in a POMDP, modern AIF resolves this issue by treating the state space as hidden, i.e., the agent must represent it via hidden latent codes inferred by some forms of artificial neural networks~\cite{Fountas2020DAIFMC, Hoeffelen2021DAICarRacing, Ccatal2020DeepActiveInference, Nguyen2025SRAIF, Nguyen2026EncoderOnlyWDPUAV, Ratul2025AcceleratingDeepLearningInference}. Specifically, deep active inference is often implemented by integrating deep neural networks (DNNs) under a form of amortized inference~\cite{Mazzaglia2022DeepAIFSurvey, Rezende2015NormalizingFlows} (using DNNs to map observations directly to hidden prior/posterior distributions instead of using an explicit likelihood matrix). Research has developed this in similar learning machine learning settings -- such as through variational inference and variational autoencoders~\cite{Kingma2014VAE} -- where the model is trained to maximize the evidence lower bound (i.e., the approximated, tractable lower bound on the log-likelihood of the observed data $p(o)$). In addition, work in deep AIF also integrates different variants of expected free energy~\cite{Friston2010FEP, Millidge2021WhenceEFE, Ororbia2022BackpropFreeRL,Ororbia2023ActivePredictiveCoding} into the agent's behavior learning; these include free energy of the future~\cite{Tschantz2020RLThroughActiveInference}, preference regret~\cite{Nguyen2026PreferenceRegret}, preference-based objectives~\cite{Sajid2022PriorPreferenceLearning, Nguyen2025SRAIF}, and variational inference EFE~\cite{Nuijten2026EFEPlanningAsVI}.

\subsection{Self-Supervised Encoder-Only Architectures}
\label{sec:encoder_only_learning}

%% encoder-only models
World models acquire their intermediate hidden states by (directly) reconstructing pixels~\cite{Fountas2020DAIFMC, Hafner2025DreamerV3, Nguyen2025SRAIF}. However, reconstruction-based models spend a great deal of model capacity on details that do not matter for control~\cite{Okada2021Dreaming, Deng2022DreamerProReconstructionFreeWM}, e.g., learning to generate a random feature on a noisy TV in the background~\cite{Burda2018RND}. 
Moreover, a decoder adds a good deal of compute cost to the world model's training process; reducing this cost would make the training pipeline more reproducible as well as more efficient. If the world model is trained online within a robot, e.g., a continual learning context, removing decoder-centric compute should generally be beneficial. Literature has investigated \emph{encoder-only architectures} to learn the latent space from only what is useful for taking actions~\cite{Deng2022DreamerProReconstructionFreeWM, Morihira2026R2Dreamer, Assran2025VJEPA2WM, Garrido2025PhysicsWorldModelVJEPA, Hansen2022TDMPC, Hansen2024TDMPC2,ororbia2025meta} by predicting next latent state values over time. In this work, we propose a spiking encoder-only active inference model that seeks to achieve a similar objective. 

%% techniques and mechanisms behind encoder-only models
Typically, without a reconstruction target (and relevant objectives), the learned representational latents can ``collapse'' to a trivial quantity, e.g., a fixed Gaussian distribution. Encoder-only methods, in the context of self-supervised learning (SSL) and RL, usually apply various techniques to avoid this. Popular methods include using information noise-contrastive estimation~\cite{Oord2018ContrastivePredictiveCodingInfoNCE}, redundancy reduction~\cite{Zbontar2021BarlowTwins}, augmentation~\cite{Grill2020BYOL}, and state masking~\cite{Garrido2024IWMJEPAIWM}; some of these SSL-mechanisms have been adapted well to deep RL. %As a result, most encoder-only work is in the RL field. 
On the other hand, work on integrating encoder-only (active inference-centric) modeling into SNNs has not been widely studied \cite{ororbia2024contrastive}. In this work, we build upon the encoder-only learning concepts of Barlow and slow-feature analysis~\cite{barlow1961possible,wiskott2002slow,Zbontar2021BarlowTwins} in order to formalize a spiking encoder-only AIF agent for learning robotic control tasks from pixels (without direct reconstruction or decoding).

\subsection{Spiking Neural Networks}
\label{sec:spiking_networks}

% general SNNs
Spiking neural networks (SNN) are composed of neurons that emit binary spikes (i.e., the nonlinearity in an SNN is discrete pulse transmission) across different layers instead of real-valued activations~\cite{Tang2020PopSAN}. A popular neuron model used to craft an SNN is the leaky-integrate-fire neuron (LIF)~\cite{Gerstner2014NeuronalDynamics}, which posits that a neuron integrates its own membrane potential from previous layer's spike trains through dendrites; it then fires a spiking signal through its axon when the membrane potential crosses a certain threshold.
This results in a great deal of natural sparsity; computation only happens when there are spikes. Therefore, SNN is usually implemented and highly suitable for low-cost, low-power devices; integrated circuits and platforms optimized for low-resource edge computing have seen great process in recent years~\cite{Davies2018LoihiNeuromorphicChip, Davies2021LoihiSurvey, Merolla2014TrueNorth}. In this work, we seek to expand research on SNN algorithms, particularly suited for RL, such that they can be deployed as embodied neuromorphic agents capable of engaging in control tasks from unstructured sensory data, e.g., pixels.

%% application of SNN in deeper models, RL, and so on
In order to achieve this, we build our AIF framework on top of surrogate gradients~\cite{Zenke2018SuperSpike, Zenke2021SurrogateGradientSNN}. This learning methodology, based on backpropagation of errors (backprop), was developed to replace the non-differentiable nature of the Heaviside (spiking) function; specifically, it computes a smooth approximation of the Heaviside function's local derivative. SNNs using this method have been shown to scale to harder problems~\cite{Ororbia2023Spiking}. However, few efforts hae investigated SNNs that  learn in context of RL and, furthermore, most of these efforts develop model-free RL schemes~\cite{ParedesValles2024NeuromorphicDrone}. Although some recent work has investigated integrating SNN elements into Dreamer-style world models~\cite{Sun2025SpikingWM, Blakowski2025NeuromorphicDreaming}, we, on the other hand, focus on crafting a spiking encoder-only world model that engages in active perception and control; notably, our model inherits and adapts the behavior learning principles of active inference to the problem of solving control tasks from raw pixel information, without sensory-level reconstruction. Note that, even though our current framework relies on surrogate gradient descent, the framework is general in that other learning schemes could be employed, e.g., eligibility-propagation \cite{bellec2020solution}.

\section{Methodology}
\label{sec:methodology}

%%%%%%%%%%%%%%%%%%%%%%%%%%%%%%%%%%%%%%%%%%%%%%%%%%%%%%%%%%%%%%%%
%\begin{figure}[!t]
\begin{wrapfigure}{r}{0.5\textwidth}
\vspace{-0.7cm}
%\begin{figure}[!t]
    \centering
    \includegraphics[width=0.75\linewidth]{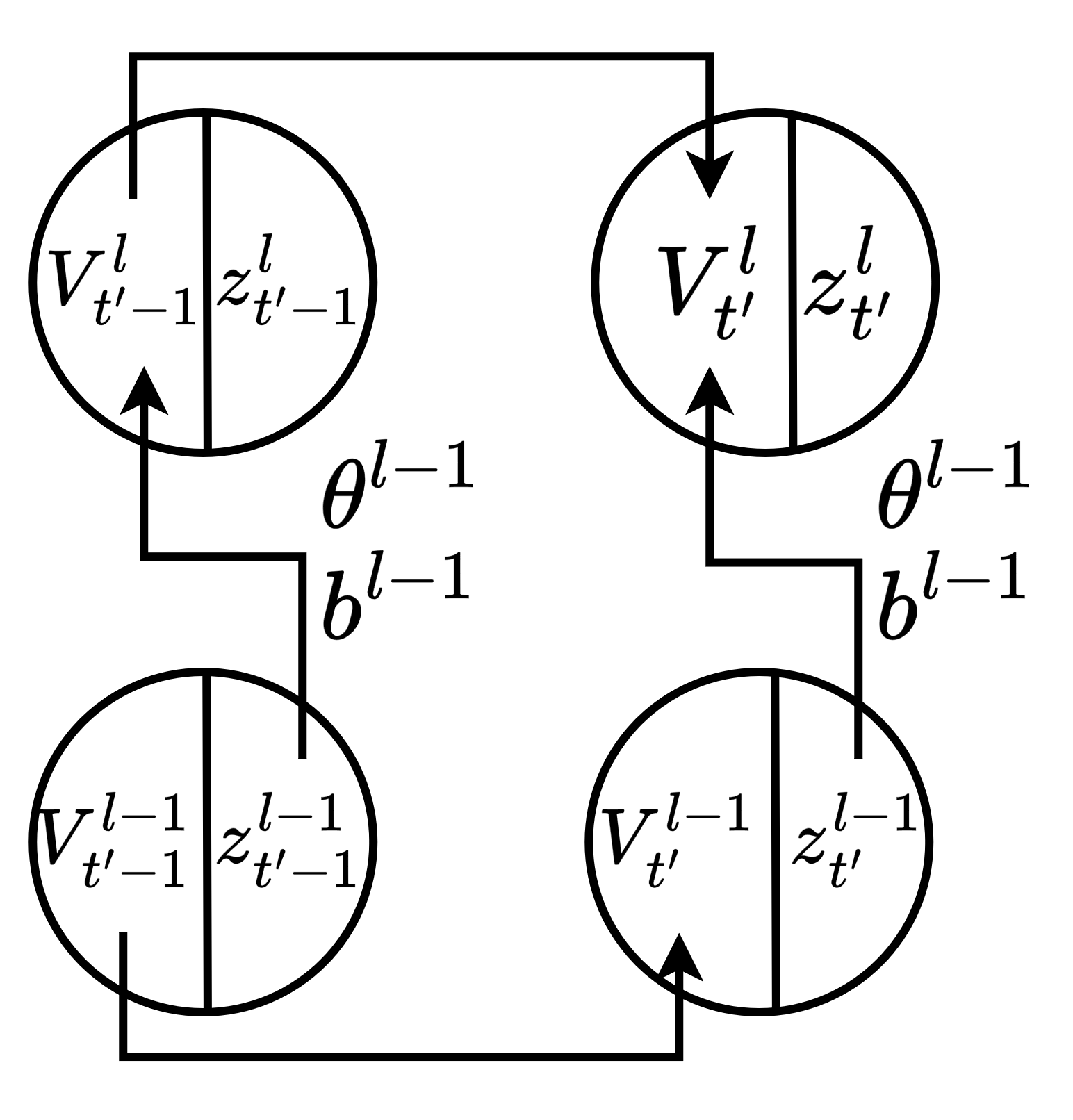}
    \caption{
    \textbf{Spiking Dynamics.} The membrane potential $V$ is updated given both the value of the membrane potential from the previous discrete time step as well as the spike activity from the previous layer.
    }
    \label{fig:spiking-dynamics}
%\end{figure}
\end{wrapfigure}
%%%%%%%%%%%%%%%%%%%%%%%%%%%%%%%%%%%%%%%%%%%%%%%%%%%%%%%%%%

Our proposed method is inspired by and integrates core mechanisms across two domains: 
spiking neural networks and active inference. 
In particular, to improve the computational efficiency of future embedded devices, we leverage the computational mechanisms that underpin spiking neural network (SNN) inference. Since edge-computing devices and (resource-constrained) robots need to interact with the outside world (an eco-niche), we frame our problem as operating within a Markovian transitional interaction problem setting. 
Furthermore, we improve our model's sampling efficiency by framing our approach in a model-based fashion; this will make the agent learn to infer unique latent representations upon each unique observation. 
The latent representations acquired are then used to optimize a policy such that it follows a prior preference distribution, increase information gain, and reduce potential future predicted surprisal. 
Lastly, we integrate spiking neural network circuitry to learning the proposed model-based system and further improve overall computational efficiency by formulating the spiking circuit such that it only leverages an encoder to learn an internal representation of an eco-niche.

We first describe our spiking encoder-only (joint-embedding) circuit model in Section~\ref{sec:spiking-circuit}. Next, we will formulate our proposed spiking active inference agent behavior learning framework in Section~\ref{sec:sp-aif}.

\subsection{Neural Circuit Encoder Dynamics} %A Spiking Encoder-Only Circuit
\label{sec:spiking-circuit}

% One paragraph talk about the overall architecture
In this work, we aim to design an SNN that learns representations of the eco-niche. In general, we use a simple representation based on leaky-integrate-fire (LIF) neurons. Formally, let $\theta^l \in \mathbb{R}^{N_{l-1} \times N_l}$ and $b^l \in \mathbb{R}^{N_l}$ denote the synaptic weights and the bias of layer $l$, respectively. Let $z^l_{t'} \in \{0, 1\}^{N_l}$ be the spike vector at layer $l$ and time $t'$ (the LIF clock time $t'$ is different from environmental time $t$, as described in Section~\ref{sec:clock_sync}). The LIF membrane potential $V^l_{t'}$ dynamics can then be described as follows:
\begin{equation}
\begin{aligned}
    \tau \frac{dV^l_{t'}}{dt'} = -(V^l_{t'} - V^l_\text{rest}) + V^l_\text{in}; \quad V^l_\text{in} = z^{l-1}_{t'} \cdot \theta^{l} + b^l
\end{aligned}
\end{equation}
where $\tau$ is the membrane time constant and $V^l_\text{rest}$ is the resting membrane potential. With time step $\Delta t'$, the discrete-time update of membrane potential then becomes $V^l_{t'+1} = \beta^l V^l_{t'} + (1 - \beta^l) \, \left[ z^{l-1}_{t'} \cdot \theta^l + b^l \right] $ where $\beta^l = e^{-\Delta t' / \tau}$. As a result, the dynamics derived from the membrane potential are (see Figure~\ref{fig:spiking-dynamics}):
\begin{equation}\label{eqn:spiking-dynamics}
\begin{aligned}
    \tilde{V}^l_{t'} = \beta^l \, V^l_{t'-1} + \left[ z^{l-1}_{t'} \cdot \theta^l + b^l \right] ; \quad z^l_{t'} = H \bigl( \tilde{V}^{l}_{t'} - V^l_\text{thr} \bigr); \quad V^l_{t'} = \tilde{V}^l_{t'} - \text{sg} \bigl( z^l_{t'} \bigr) \, V^l_\text{thr}
\end{aligned}
\end{equation}
where $H$ is the Heaviside function, $\text{``sg''}$ is the stop gradient operator, and $\tilde{V}^l_{t'}$ is the intermediate (pre-reset) membrane potential. The stop gradient is applied at the membrane voltage spiking subtraction step because the gradient should only back-propagate through the linear transformation. In this work, we set $V_\text{rest} = 0$ and omit the $1-\beta$ when computing $\tilde{V}^l_{t'}$, for simplicity.

\subsubsection{Surrogate Gradient Descent}
\label{sec:surrogate_gradients}

%% surrogate gradient formulation
To adapt the parameters (synaptic efficacies) of the spiking circuitry underwriting our encoder-only AIF agent, we leverage backpropagation of errors~\cite{Rumelhart1986BackPropagation} (backprop). However, the Heaviside function $H$ in the spiking dynamics (Equation~\ref{eqn:spiking-dynamics}) inherently does not have an useful gradient, preventing the use of backprop (which requires full differentiability). As a result, we replace the derivative of $H$ with a surrogate based on the arctangent function. This will make the backward pass of the membrane potential and the spiking dynamics, and the corresponding gradients, the following: 
\begin{equation}\label{eqn:surrogate-gradient}
\begin{aligned}
    \frac{\partial z^l_{t'}}{\partial \tilde{V}^l_{t'}} \approx \frac{\alpha / 2}{ 1 + \left[ \bigl( \tilde{V}^l_{t'} - V^l_\text{thr} \bigr) \, \alpha \, \pi / 2 \right]^2 }; \quad 
    \frac{\partial \tilde{V}^l_{t'}}{\partial \theta^l} = \bigl(z^{l-1}_{t'} \bigr)^{\top} + \beta \frac{\partial \tilde{V}^l_{t'-1}}{\partial \theta^l}; \quad 
    \frac{\partial \tilde{V}^l_{t'}}{\partial b^l} = \mathbf{1} + \beta \frac{\partial \tilde{V}^l_{t'-1}}{\partial b^l} . 
\end{aligned}
\end{equation}
% Also have some equations about learnable threshold and learnable leak rate beta
% Learnable threshold and beta
In addition to learning weights and biases of the SNN, we learn the leak rate $\beta^l$ and the firing threshold $V_\text{thr}^l$ for each neuron (or for each channel of each spatial location in convolutional layers). This allows each neuron to learn its own firing behavior. Because the leak rate must be in $\left[ 0, 1 \right]$ range and the firing threshold must be positive, we learn the unconstrained parameters $\hat{\beta}^l$ and $\hat{V}^l_\text{thr}$ such that $\beta^l = \sigma \left( \hat{\beta}^l \right)$ and $V^l_\text{thr} = \text{softplus} \left( \hat{V}^l_\text{thr} \right)$ where $\sigma$ is the (logistic) sigmoid function. 
% Should we also derive the gradient of leak rate and V threshold here? Viet: Maybe that is too trivial we can leave that out

\subsubsection{Neural Clock Synchronization}
\label{sec:clock_sync}
% Talk about how the time sync intra-module (encoder, srssm, and so on)
% time sync intra-module, clock philosophy
The LIF dynamics evolve based on a neural clock $t'$, which is distinct from the discrete environmental clock $t$. This LIF clock is nested in each forward call to the LIF neuron, and thus within each time-step $t$. Specifically, at every environmental step, each spiking module -- e.g., the encoder, actor, posterior, and prior -- runs their own clock for $\kappa$ steps. Within a module, all layers share the same clock and are updated in order of depth so that the spike $z^{l-1}_{t'}$ reach layer $l$ at the same time-step $t'$. The input is held constant for $\kappa$ steps to drive the first LIF encoding layer, i.e., observation $o_t \rightarrow z^0_{t'}$. Additionally, all membrane potentials start at rest, i.e., $V^l_0 = 0$, and each module only emits spikes from its last layer at the final clock step $t' = \kappa$. The neural clock synchronizes between modules in order of computation: a downstream module starts its clock only after an upstream module finishes its own, and therefore does not observe the upstream modules' intermediate spikes and membrane potentials. The main intuition behind this design is to separate the roles within the SNN. We argue that memory and temporal information should be encapsulated via recurrency across environmental time-steps $t$, whereas the spiking neural clock steps $\kappa$ allow a module to integrate information and evidence from a fixed input into a single spiking output. In our work, we use $\kappa = 2$.

% model spiking objectives used in training
\subsubsection{Spike Regularization}
\label{sec:spike_regularization}

In our spiking world model, which is notably decoder-free, every learning signal must pass through the encoder's spike trains. As a consequence, if this encoder's neurons have their membrane potential values be too weak or too strong, the neurons might never spike or always spike; either case produces unusable features. If too many of neurons do not fire, the encoder's representations would ``collapse''. To prevent this, we seek to regularize each neuron's spiking behavior in the encoder to keep the neuron firing rate within a particular range. In order to achieve this, we follow common practices on spike regularization where we limit the spike rate to a particular rate or range/band~\cite{Bellec2018LSTMSNN, Zenke2021SurrogateGradientSNN}. In this work, we specifically regularize model spiking behavior by penalizing the final spike rate of the representational latent state posterior of the observations (see Section~\ref{sec:srssm}) toward $0.1$; we call this objective the ``global spike rate'' $\mathcal{L}_\text{GR}$. Formally, given an arbitrary spike vector $w$, with dimension $D^w$, and a global target spike rate $\chi$, the global spike rate objective $\mathcal{L}_\text{GR}$ can be formulated through a simple L2 loss:
\begin{equation}
\begin{aligned}
    \mathcal{L}_\text{GR}(w) = \left[ \left(\frac{1}{D^w} \sum_{v=1}^{D^w}{w_v} \right) - \chi \right]^2
\end{aligned}
\end{equation}
where $\chi = 0.1$ is the target mean spiking rate of the spike vector $w$. In Section~\ref{sec:inf-obj}, we concretely apply this function to the hidden recurrent state's spike vector with a small weight, so that it gently biases the overall activity as opposed to constraining individual units.

However, a constraint on the mean spiking rate cannot completely prevent each individual neurons from ``under-spiking'' or ``over-spiking''. To prevent these cases, we propose penalizing each unit in the encoder module if it has a spike rate outside of a particular band, e.g., $[0.01, 0.5]$; we call this objective the ``spike rate band'' $\mathcal{L}_\text{RB}$. Formally, let $\mathcal{W}$ be the set of all spiking layers within an arbitrary module, e.g., encoder. Let $r^{l,u}$ be the spike rate at the unit $u$ in layer $l$ within $\mathcal{W}$, averaged over $\kappa$ clock steps $t'$ and batch elements $M = B \times T$ (with mini batch size $B$ and batch environmental length $T$). Given a chosen band $ \left[ \nu_{\min}, \nu_{\max} \right] $, we formulate the spiking rate band objective as follows:
\begin{equation}
\begin{aligned}
    \mathcal{L}_\text{RB}(\mathcal{W}) = \sum_{l \in \mathcal{W}} {  \frac{1}{D^l} \sum_{u=1}^{D^l}{ \left[ \text{relu} \left( 1 - \frac{r^{l,u}}{\nu_{\min}} \right) + \text{relu} \left( \frac{r^{l,u}}{\nu_{\max}} - 1 \right) \right] } }
\end{aligned}
\end{equation}
where $\text{relu}(x) = \max(x, 0)$ (the linear rectifier). Units that have their average firing rate in the target range $\left[ \nu_{\min}, \nu_{\max} \right]$ are crucially not penalized. However, one final issue with this objective is that the spikes are binary, which means that the spike rate might not have any gradient at all. Therefore, we perform straight-through gradient estimation~\cite{Bengio2013StraightThroughGradient} by relying on how far away an actual pre-reset membrane potential $\tilde{V}$ is from the actual firing threshold $V_\text{thr}$. Based on this straight-through estimator, formally, the backward pass uses the gradient of the following soft forward computation:
\begin{equation}
\begin{aligned}
    r^{l,u} = \frac{1}{\kappa M} \sum_{b=1}^{\kappa M}{z^{l,u}_b} + 
    \frac{1}{\kappa M} \sum_{b=1}^{\kappa M}{ \sigma \left( \tilde{V}^{l,u}_b - \tilde{V}^{l,u}_\text{thr} \right) }
    - \text{sg} \left[  \frac{1}{\kappa M} \sum_{b=1}^{\kappa M}{ \sigma \left( \tilde{V}^{l,u}_b - \tilde{V}^{l,u}_\text{thr} \right) }  \right]
\end{aligned}
\end{equation}
where $\sigma$ is the (logistic) sigmoid, i.e., $\sigma(x) = \frac{1}{1+e^{-x}}$; ``sg'' is the stop gradient operator; and $z^{l,u}_b \in \{ 0, 1 \}$ is the spike at layer $l$, unit $u$ at position $b$ in $\kappa M$. Further note that we use $\nu_{\min} = 0.01$ and $\nu_{\max} =0.5$.

\subsection{The Active Inference Cognitive-Control Agent}
\label{sec:sp-aif}

Building upon the spiking dynamics above, we design our proposed encoder-only active inference agent to interact with the environment. Our model takes inspiration from model-based control such as Dreamer~\cite{Hafner2025DreamerV3} and TDMPC~\cite{Hansen2022TDMPC, Hansen2024TDMPC2}, joint-embedding predictive architectures~\cite{Garrido2024IWMJEPAIWM} (JEPA), and various encoder-only representation learning mechanisms, such as BYOL~\cite{Grill2020BYOL}, UMAIF~\cite{Nguyen2026UMAIF}, R2-Dreamer~\cite{Morihira2026R2Dreamer}, and CAIF~\cite{Mazzaglia2021ContrastiveAIF}. Particularly, our spiking encoder-only AIF agent learns adapts our proposed spiking recurrent state space model (Section~\ref{sec:srssm}) within the framing of a joint-embedding architecture~\ref{sec:joint-emb}. Our inference model is trained with novel objectives designed with spiking behavior in mind (Section~\ref{sec:inf-obj}). Finally, the AIF agent is optimized under actor-critic settings, learning to take actions to optimize for both instrumental and epistemic objectives (Section~\ref{sec:pol-obj}).

\subsubsection{The Spiking Recurrent State Space Model}
\label{sec:srssm}

To act under partial observability, the agent maintains a belief over a hidden state distribution that represents its environment. We build our spiking recurrent state space model (SRSSM) based on LIFs and the recurrent state space model~\cite{Hafner2025DreamerV3, Hafner2019Planet}, which combines a deterministic recurrent memory with a stochastic latent state. Note that deep active inference agents employ a similar idea; a stochastic latent distribution is maintained as a belief of the eco-niche and is often updated by approximating the posterior and correct prior beliefs~\cite{Nguyen2025SRAIF}. Specifically, at  discrete environmental time $t$ (different from the SNN clock time $t'$ of Section~\ref{sec:spiking-circuit}), our SRSSM maintains a recurrent state $h_t$ that carries throughout Markovian time-steps. However, the SRSSM only communicates the stochastic information to the rest of the agent through a binary spike vector $z_t$, the stochastic state $s_t$ (i.e., a categorical distribution) is inferred directly from this spike vector $z_t$. Formally, the SRSSM is composed of the following elements:
\begin{equation}
\begin{aligned}
    &\text{Recurrent (deterministic state): } && h_t = f\bigl( h_{t-1}, s_{t-1}, a_{t-1} \bigr) \\
    &\text{Spike Readout: } && z_t = g \bigl( h_t \bigr) \in \{ 0, 1 \}^D \\
    &\text{Posterior: } && s_t \sim q \bigl( s_t \mid z_t, e_t \bigr) \\
    &\text{Prior: } && \hat{s}_t \sim p \bigl( s_t \mid z_t \bigr)
\end{aligned}
\end{equation}
where $e_t$ is the embedding that results from encoding the observation $o_t$ using our spiking encoder $\mathcal{E}$ at time $t$ (described in the last section), $a_{t-1}$ is the previous action, and $D$ is the state space size. The posterior incorporates the current observation. In contrast, the prior predicts the next latent from the spike readout alone, allowing the agent to predict future state trajectory without making new observations.

\begin{figure}[!t]
\centering
\includegraphics[width=1.0\linewidth]{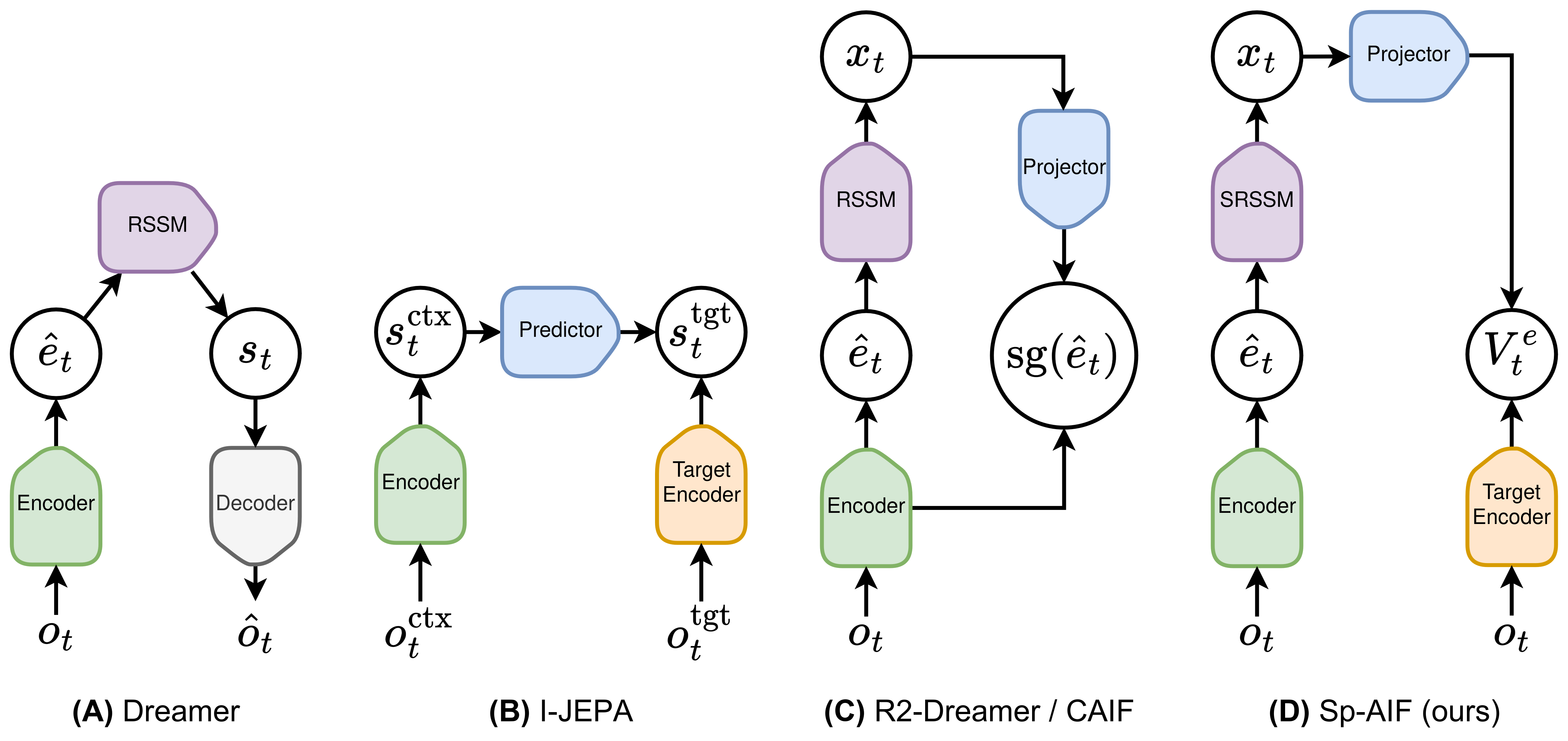}%
\caption{Comparison across different representation learning architectures.}
\label{fig:arch-comparison}
\end{figure}

\subsubsection{Joint-Embedding Architectures}
\label{sec:joint-emb}

Following research work from deep active inference~\cite{Friston2016AIFandLearning, Nguyen2025SRAIF}, we seek to optimize our world model based on the variational free energy objective. However, since the reconstruction head is not available in an encoder-only setup, we resolve this by relying on the concept of state uniqueness maximization (instead of observation prediction/decoding accuracy maximization). Specifically, we argue that an agent can learn the semantics of observation by mapping each posterior to a feature from a fixed target encoder. A similar concept has been applied in BYOL~\cite{Grill2020BYOL} and I-JEPA~\cite{Garrido2024IWMJEPAIWM} designs.

Instead of training our SRSSM through an encoder-decoder setup, we construct a joint-embedding architecture, inspired by I-JEPA~\cite{Garrido2024IWMJEPAIWM}, which consists of an online (learned) branch and a fixed (non-learned) target branch. Furthermore, in this model, the latent representations are trained to agree with the observation (deterministic) embeddings (produced by the target branch) instead of the observation itself. Particularly, in the online branch, our spiking encoder maps observation $o_t$ to the embedding membrane potential $V^e_t$. At the same time, the SRSSM infers the spiking posterior $s_t \sim q(s_t \mid z_t, e_t)$, and a projector $P \in \mathbb{R}^{D \times D^E}$ ($D^E$ is the embedding size) maps the model feature $x_t = [s_t, z_t]$ to feature vector $y_t = x_t \cdot P$. In addition, in the fixed target branch, a fixed target encoder embeds the same observation $o_t$, and we take the membrane potential $V_t^e \in \mathbb{R}^{D^E}$ of its final spiking layer as the target. Following BYOL~\cite{Grill2020BYOL}, the target encoder receives no gradient; this is done by stopping gradient at $V^e_t$ (again, through use of a stop-gradient operator). The target encoder's parameters $\bar{\theta}$ are then made to track the main online encoder's parameters $\theta$ through an exponential moving average, i.e., $\bar{\theta} \leftarrow \rho \, \bar{\theta} + (1 - \rho) \, \theta$; in our work, we use $\rho = 0.995$.

Note that Dreamer~\cite{Hafner2025DreamerV3} leverages both encoder and RSSM to approximate the posterior $s_t$ before feeding it into the decoder to reconstruct the observation directly. I-JEPA~\cite{Garrido2024IWMJEPAIWM} preprocesses observation into a masked context (``ctx'') and target (``tgt'') values and then embeds each using an online and fixed target encoder, respectively. It then use a predictor to predict the target state from the context state. R2-Dreamer~\cite{Morihira2026R2Dreamer} and CAIF~\cite{Mazzaglia2021ContrastiveAIF} utilize a single online encoder to encode observations into embedding space, serving as a target for a projected state, ultimately optimizing via Barlow Twins~\cite{Zbontar2021BarlowTwins} and InfoNCE~\cite{Oord2018ContrastivePredictiveCodingInfoNCE} objectives, respectively. 
Lastly, Sp-AIF (ours) uses a fixed target encoder in order to infer the frozen target membrane potential of the embedding space. To optimize the inference model in our design, the spiking states that are output from the SRSSM are then projected to this space to drive a Barlow Twins objective. A (visual) comparison between the different model architectures/setups is also provided in Figure~\ref{fig:arch-comparison}.

\subsubsection{Model Inference Objectives}
\label{sec:inf-obj}

%% variational free energy
As mentioned in Section~\ref{sec:joint-emb}, our variational free energy objective does not optimize an observation generation/decoding accuracy, we adapt the objective using our two branches (i.e., online and target). Concretely, we align the two branches with a redundancy-reduction objective~\cite{Zbontar2021BarlowTwins}. As mentioned before, $y_i = x_i \cdot P$ is the projected feature from the spike vector of states $x_i = [ s_i, z_i ]$, with $i \in \{ 1, 2, \dots, M \}$ and shape $M = B \times T$ (mini batch size $B$ and batch environmental length $T$). Let $\mathbf{y}_i$ and $\mathbf{V}_i$ be the standardized vector over the dimension $M$. Formally, we employ the following:
\begin{equation}
\begin{aligned}
    \mu^\mathbf{y} = \frac{1}{M} \sum_{i=1}^{M}{y_{i}}; \quad
    \sigma^\mathbf{y} = \sqrt{\frac{1}{M} \sum_{i=1}^{M}{ \left( y_i - \mu^\mathbf{y} \right)^2 } } ; \quad
    \mathbf{y}_i = \frac{y_i - \mu^\mathbf{y} }{ \sigma^\mathbf{y} + \epsilon } \\
    \mu^\mathbf{V} = \frac{1}{M} \sum_{i=1}^{M}{V_{i}}; \quad
    \sigma^\mathbf{V} = \sqrt{\frac{1}{M} \sum_{i=1}^{M}{ \left( V_i - \mu^\mathbf{V} \right)^2 } } ; \quad
    \mathbf{V}_i = \frac{V_i - \mu^\mathbf{V} }{ \sigma^\mathbf{V} + \epsilon }
\end{aligned}
\end{equation}
where $\mu$ and $\sigma$ denote the mean and standard deviation of the corresponding vector ($\mathbf{y}$ for projected feature and $\mathbf{V}$ for the encoding's membrane potential) across the mini-batch (across both batch size and discrete time axes). In this work, we use $\epsilon = 0.0001$ to improve numerical stability as the standard deviations $\sigma^\mathbf{y}$ and $\sigma^\mathbf{V}$ approach $0$. After computing the standardized values for the projected features $y_i$ and the target encoded membrane potential $V_i$ (of the current observation's representation), we compute the cross-correlation matrix $C = \frac{1}{M} \sum^M_{i=1}{ \mathbf{y}_i \cdot \mathbf{V}_i^\top }$. This matrix represents the correlation across all pairs of features in $D^E$, averaged over all items in the batch. Finally, we formulate our full joint-embedding loss as follows:
\begin{equation}
\begin{aligned}
    \mathcal{L}_\text{JE} = \sum_{j=1}^{D^E}{ \Bigg[ \bigl( 1 - C_{jj} \bigr)^2 \Bigg] } + \lambda \sum_{j=1}^{D^E}{ \left[ \sum_{k=1, k \neq j}^{D^E}{ \left[ C_{jk}^2 \right] } \right] }; \quad C_{jk} = \frac{1}{M}\sum_{i=1}^{M}{ \left[ \mathbf{y}_{ij} \cdot \mathbf{V}_{ik} \right] }
\end{aligned}
\end{equation}
where the first term of our proposed Sp-AIF objective makes each element in the latents agree with corresponding dimension of the membrane potential of the target embedding. The second term de-correlates different dimensions to avoid representational collapse and is weighted in by a fixed constant $\lambda = 0.0005$. Since $\mathbf{y}_i$ comes from the SRSSM and the spiking encoder in the online branch, and the fixed target membrane potential depends only on observation $o_t$, the objective requires the latent information to carry useful semantic information from the observation without inducing (representational) collapse. Finally, we make use of the membrane potential of the target embedding, as opposed to the spikes directly, because binary values can yield poor correlation measurements when firing rates are low and scattered across time.

% One paragraph that formulate everything inference model learning into one big objective
In general, the inference (world) model is optimized in the following manner. 
\textbf{1)} Following prior work in active inference~\cite{Friston2003InferenceBrain} and model-based RL~\cite{Hafner2025DreamerV3}, we minimize the KL divergence between the posterior and the prior over the state distributions (to correct beliefs upon obtaining a new observation). 
Next, \textbf{2)} We optimize our system's representation learning ability by training the joint-embedding model with Barlow-Twins' redundancy reduction objective~\cite{Zbontar2021BarlowTwins}, i.e., $\mathcal{L}_\text{JE}$, which mitigates possible representational collapse (Section~\ref{sec:joint-emb}).
Following this, \textbf{3)} we regularize the global spiking behavior (through the spikes of the deterministic states $z$). 
Lastly, \textbf{4)} we regularize the spiking behavior of our encoder module, i.e., $\mathcal{E}$, such that the spiking rate of each unit lives within a target range. Formally, our inference model's full objective is:
\begin{equation}
\begin{aligned}
    \mathcal{L} = \text{D}_\text{KL} \bigl[ q(s \mid z, e) \parallel p(s | z) \bigr] \, + \, \mathcal{L}_\text{JE} + \xi \mathcal{L}_\text{GR}(z) + \mathcal{L}_\text{RB}(\mathcal{E})
\end{aligned}
\end{equation}
where $\xi = 0.01$ is the weight factor applied to the global spiking rate objective.

\subsubsection{Behavioral Policy Objectives}
\label{sec:pol-obj}

In this work, we follow AIF process theory and train our agent system such that it minimizes expected free energy (EFE)~\cite{Friston2017AIFProcessTheory, Friston2017Curiosity, Friston2015Epistemic, Millidge2021WhenceEFE}. We train the spiking policy network $\pi$ to emit actions $a$ such that the agent balances and optimizes both instrumental and epistemic quantities. Firstly, the instrumental signal focuses on training the agent to take actions following a prior determined goal (the prior preference). In this work, we use the environmental reward as the main instrumental signal to train the agent, due to application of the complete class theorem \cite{wald1947essentially} and following work in RL~\cite{Sutton2018RLBook}. Next, we train our agent to reduce future uncertainty using the epistemic signal; we reward the agent when it takes an uncertain action $a$ given state $s$ (such that this predicts finding future, highly uncertain states). This is also known as intrinsic reward or motivation~\cite{Barto2013IntrinsicMotivation, Oudeyer2007IntrinsicMotivation, Biehl2018IntrinsicMotivationAIF}, a mechanism that  promotes intelligent exploration of an environment. Notably, the epistemic signal trains the agent to take actions that could possibly lead to gaining future information that reduces uncertainty over model parameters. Formally, at every environmental time-step $t$, we compute and minimize the EFE for each projected future time-step $t^*$ as follows:
\begin{align}
    G_{t^*}(\pi) &= -\underset{\text{information gain}}{\underbrace{\textbf{IG} (s_{t^*} ; \theta \mid z_{t^*})}} \label{eqn:info-gain}\\
    % &= \underset{\text{model parameters}}{\underbrace{\mathbf{H} \left[ \mathbf{E}_{q(s_{t^*})} q(\theta \mid s_{t^*}) \right]}} \label{eqn:efe-model}\\
    & -\underset{\text{state exploration}}{\underbrace{ \mathbf{H} \left[ \mathbf{E}_{q(s_{t^*})} q(s_{t^*} \mid a_{t^*}, s_{t^* - 1}, z_{t^* - 1}, \theta) \right] }} \label{eqn:efe-state}\\
    & -\underset{\text{action exploration}}{\underbrace{ \mathbf{H} \left[ \mathbf{E}_{q(s_{t^*}, \theta)} q(a_{t^*} \mid s_{t^*}, \theta) \right] }} \label{eqn:efe-action}\\
    & -\underset{\text{reward signal}}{\underbrace{ R(r_{t^*} \mid s_{t^*}) }} \label{eqn:efe-reward} .
\end{align}
In this objective, Equation~\ref{eqn:info-gain} denotes the maximization of the expected information gain related to the transitional model's parameters and state when observing the next predicted state $s_{t^*}$. This equation is computed by subtracting the mean of the entropy across all models within a particular ensemble from the entropy of the mean ensemble model. Formally, this entails calculating: 
\begin{align}
    \textbf{IG}(s_{t^*} ; \theta \mid z_{t^*}) = \mathbf{H}\left[ \mathbb{E}_{q(\theta)} q(s_{t^*} \mid z_{t^*}, \theta) \right] - \mathbb{E}_{q(\theta)} \mathbf{H} \left[ q(s_{t^*} \mid z_{t^*}, \theta) \right] .    
\end{align}
Next, Equation~\ref{eqn:efe-action} shows the term related to the maximization of entropy over predicted action in order to reward the agent for exploring novel policies and environmental domains. This is similar to the internal action entropy reward widely used in soft actor-critic algorithms of RL~\cite{Haarnoja2018SAC, Haarnoja2018SACAPP}. Finally, Equation~\ref{eqn:efe-reward} provides the main instrumental signal/term from the environment; this rewards the agent once it completes a task.
% Maybe have a section talking about GAE lambda and the whole actor critic thinggy if neccesary. Viet: this is trivial for an SNN paper

\section{Experimental Results}
\label{sec:results}

% \textcolor{purple}{AO: we will measure things like "global sparsity", per-module sparsity, return/reward curves (per step/episode), R-stability, and possibly metrics that probe the effective dimensionality of our controller circuit (stable rank, participation ratio, Rankme, etc.)}

In this work, we seek to empirically answer the following research questions:
\begin{itemize}[noitemsep, topsep=2pt]
    \item Can a spiking encoder-only form of active inference learn a competitive control policy from pixels?
    \item What is the (estimated) energy efficiency of the proposed Sp-AIF agent as compared to other encoder-only and encoder-decoder methods?
    \item How do each of our modeling components -- the joint-embedding architecture and the per-unit spiking firing rate regularization -- contribute to the overall performance of the proposed Sp-AIF?
    \item Why does the encoder-only spiking agent require per-unit spiking regularization and how does this prevent representational collapse?
\end{itemize}

\subsection{Simulation Setup}
\label{sec:results-sim}
% \textcolor{purple}{AO: Describe niches/environments here}

%% benchmarks / environments
We evaluate our agent framework on $6$ control tasks taken from the DeepMind Control Suite (DMC) benchmark~\cite{Tassa2018DMControl}. These tasks include: 
\emph{finger spin}, \emph{hopper hop}, \emph{quadruped run}, \emph{walker walk}, \emph{walker run}, and \emph{cheetah run}. 
Each task features a continuous action space of different dimensionalities, varied from $2$ to $12$. Since our target experimental setting is the POMDP, the observation space is made up of RGB images with resolution $64 \times 64$ pixels and has a (channel) depth of $3$. DMC uses a dense reward setting and, for experimental simplicity, we leveraged this to better guide our instrumental signal when computing the EFE (of Equation~\ref{eqn:efe-reward}); future work will investigate the Sp-AIF's application on sparse rewards. The number of training environment steps was constrained to $1$ million, for each agent per task.

%% baselines (and potentially how we reimplemented them)
To satisfy our experimental objectives above, we compare our agents against powerful, non-spiking encoder-only models: contrastive active inference~\cite{Mazzaglia2021ContrastiveAIF} (CAIF), V-JEPA~\cite{Bardes2024VJEPA}, our implemented spiking variant of the DreamerV3 model~\cite{Hafner2025DreamerV3} (SDRM). Finally, we also train and run the most faithful DreamerV3 system in order to provide relevant ``non-spiking'' reference performance. 
Apart from these agents, we want to investigate our proposed spiking encoder-only circuit as well as its corresponding joint-embedding architecture, notably probing how each contributes to overall performance. Therefore, we compare our agent with two other spike-model variant agents: 
one without the proposed spiking regularization, and one without the joint-embedding training target (with an online target). 
For each environment-agent combination, we run $4$ trials and record the mean and standard deviation across trials for each metric that we propose in order to provide a measure of statistical confidence.

\subsection{Task Performance}
\label{sec:results-perf}

\begin{figure}[!t]
\centering
\includegraphics[width=0.565\linewidth]{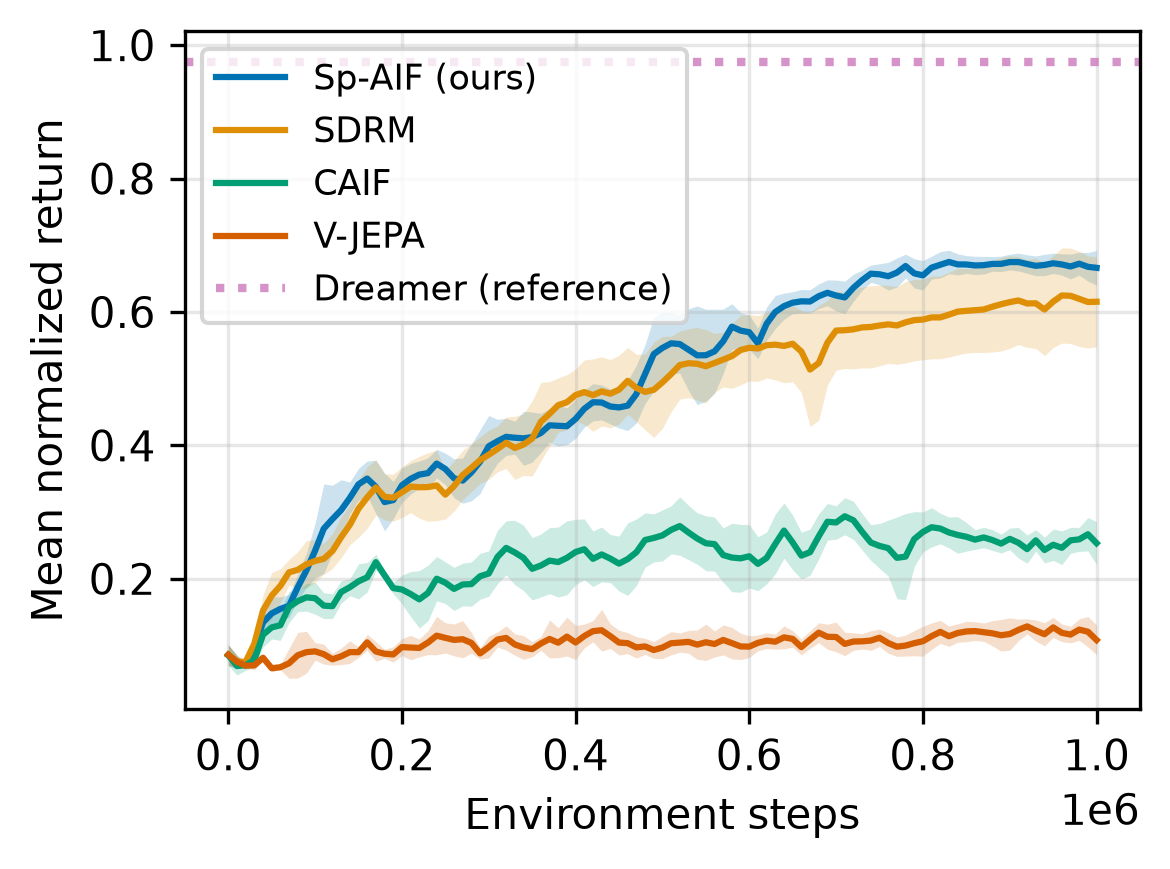}%
\caption{Aggregate mean normalized return across tasks with mean (solid) $\pm$ std (shaded region). The dotted line is the reference non-spiking Dreamer in episode averaging over the last $50$ evaluation episodes and across trials.}
\label{fig:aggregate_reward_curve}
\end{figure}

\begin{table}[!t]
\centering
\caption{Episodic and mean normalized (norm.) return on DMC (mean $\pm$ std over trials). Best in \textbf{bold}, second \underline{underlined}. Higher is better.}
\label{tab:overall_task_performance}
\begin{tabular}{lcccc}
\toprule
Task & Sp-AIF (ours) & SDRM & CAIF & V-JEPA \\
\midrule
Finger Spin & \textbf{857.0 $\pm$ 25.2} & \underline{610.0 $\pm$ 20.7} & 515.2 $\pm$ 60.1 & 15.5 $\pm$ 7.8 \\
Hopper Hop & \textbf{228.4 $\pm$ 7.9} & \underline{51.0 $\pm$ 85.8} & 1.7 $\pm$ 0.1 & 0.0 $\pm$ 0.0 \\
Quadruped Run & \underline{378.1 $\pm$ 88.3} & \textbf{386.9 $\pm$ 36.3} & 125.5 $\pm$ 51.0 & 65.7 $\pm$ 32.7 \\
Walker Walk & \underline{552.6 $\pm$ 56.9} & \textbf{669.8 $\pm$ 123.1} & 140.7 $\pm$ 79.2 & 139.3 $\pm$ 61.2 \\
Walker Run & \underline{221.8 $\pm$ 24.4} & \textbf{302.8 $\pm$ 45.4} & 55.7 $\pm$ 25.1 & 56.2 $\pm$ 18.2 \\
Cheetah Run & \underline{205.1 $\pm$ 36.9} & \textbf{352.3 $\pm$ 14.9} & 124.0 $\pm$ 7.4 & 179.6 $\pm$ 44.0 \\
\midrule
Mean (norm.) & \textbf{0.67} & \underline{0.61} & 0.25 & 0.10 \\
\end{tabular}
\end{table}

\begin{table}[!t]
\centering
\caption{Relative stability on DMC (mean $\pm$ std over trials). Best in \textbf{bold}, second \underline{underlined}. Lower is better.}
\label{tab:r_stability}
\begin{tabular}{lcccc}
\toprule
Task & Sp-AIF (ours) & SDRM & CAIF & V-JEPA \\
\midrule
Finger Spin & \textbf{0.09 $\pm$ 0.01} & \textbf{0.09 $\pm$ 0.03} & \underline{0.22 $\pm$ 0.02} & 0.50 $\pm$ 0.03 \\
Hopper Hop & \textbf{0.18 $\pm$ 0.04} & \underline{0.70 $\pm$ 0.43} & 0.89 $\pm$ 0.11 & 0.95 $\pm$ 0.02 \\
Quadruped Run & \textbf{0.16 $\pm$ 0.09} & \underline{0.23 $\pm$ 0.03} & 0.80 $\pm$ 0.01 & 0.85 $\pm$ 0.01 \\
Walker Walk & \underline{0.19 $\pm$ 0.03} & \textbf{0.13 $\pm$ 0.03} & 0.42 $\pm$ 0.08 & 0.38 $\pm$ 0.13 \\
Walker Run & \textbf{0.19 $\pm$ 0.05} & \underline{0.20 $\pm$ 0.05} & 0.34 $\pm$ 0.08 & 0.40 $\pm$ 0.16 \\
Cheetah Run & 0.30 $\pm$ 0.01 & \textbf{0.23 $\pm$ 0.04} & 0.46 $\pm$ 0.02 & \underline{0.26 $\pm$ 0.03} \\
\hline
\end{tabular}
\end{table}

\begin{figure}[!t]
\centering
\includegraphics[width=\linewidth]{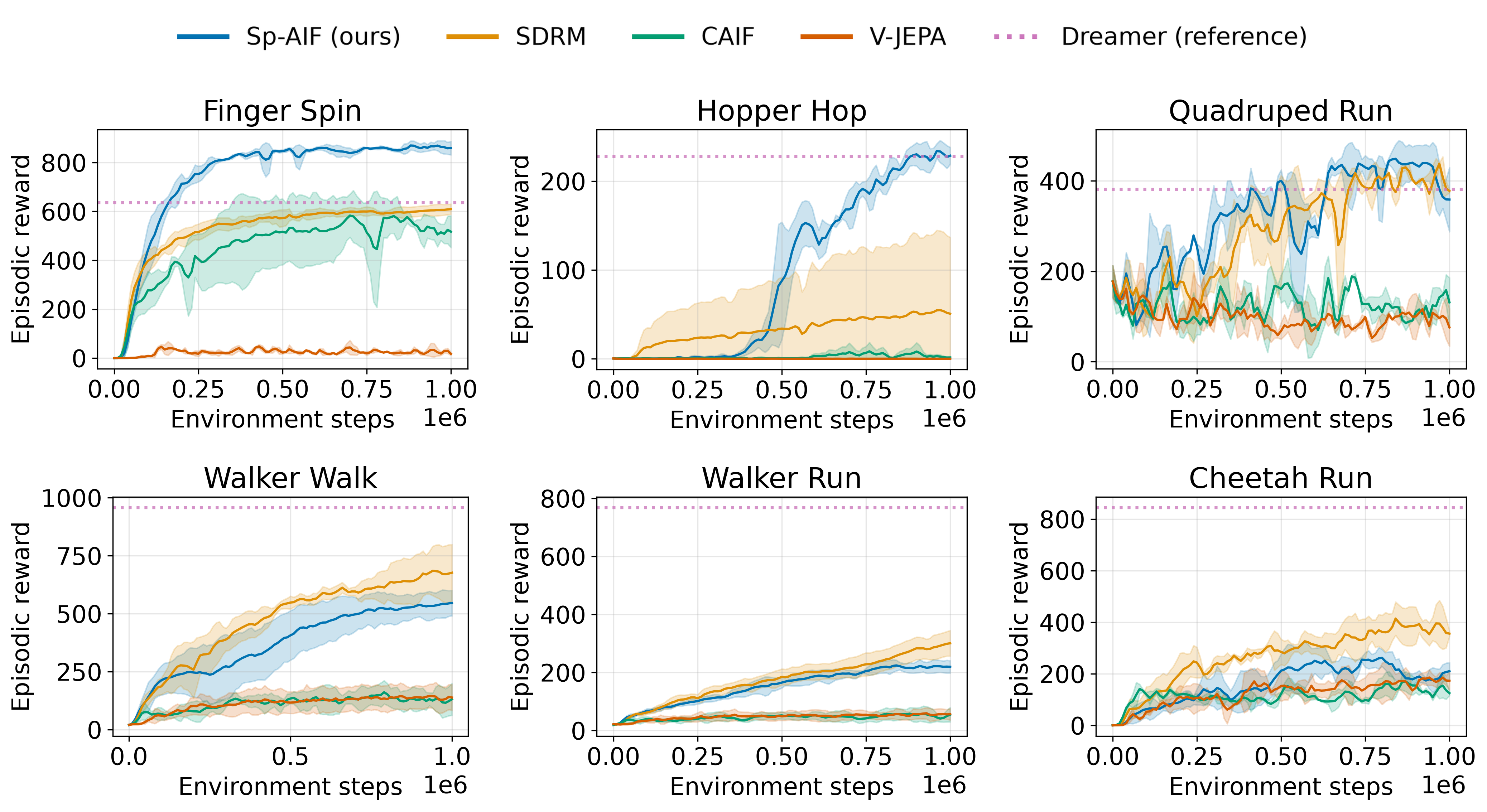}%
\caption{Episodic return curve through training environmental time for each task across trials. The metric is computed with mean (solid line) and std (shaded region).}
\label{fig:per_task}
\end{figure}

To study how competitive our proposed agent is when compared to existing model baselines, we measure the episodic cumulative reward from the last $50$ evaluation episodes, with training disabled (see Table~\ref{tab:overall_task_performance}, Figure~\ref{fig:aggregate_reward_curve}, and Figure~\ref{fig:per_task}). In addition, to see how well the proposed spiking agents' performance compare with the original, non-spiking Dreamer, the mean normalized (norm.) averages over tasks (with results for each agent) is calculated by dividing the return by the non-spiking Dreamer's return on the same task, and further capped at $1$. 
Lastly, we record a metric that probes how stable an agent is when solving a task across different episodes, namely R-stability, a complementary proposed in~\cite{Ororbia2023ActivePredictiveCoding} (see Table~\ref{tab:r_stability}). Formally, given a window moving average of episodic reward, over a particular window $\mathcal{W}$, containing the last number evaluation episodes $K_e$, we compute the R-stability in the following manner:
\begin{equation}
\begin{aligned}
    \text{R-stability} = \frac{1}{K_e} \sum_{i=1}^{K_e} { \left| \frac{\mathcal{W}_i - \max (\mathcal{W})}{\max (\mathcal{W}) } \right| }
\end{aligned}
\end{equation}
where $\mathcal{W}_i$ is each smoothened cumulative reward value within $\mathcal{W}$. In this case, we set $K_e = 100$ and the window history length to be $\mathcal{W} = 100$.

% Talk about performance result analysis here
In general, as observed in our results, Sp-AIF achieves better mean normalized return across all tasks as compared to other agents/baselines (see Table~\ref{tab:overall_task_performance} and Figure~\ref{fig:aggregate_reward_curve}), followed by the spiking dreamer (SDRM) model variant. On individual tasks, our Sp-AIF's performance is higher than all other agents on Finger Spin and Hopper Hop (see Figure~\ref{fig:per_task}). For the other tasks, Sp-AIF comes in second place and, in the Finger Spin task, Sp-AIF outperforms the non-spiking, encoder-decoder baseline. Regarding R-stability, Sp-AIF leads in $3$ out of $6$ tasks, demonstrating more stable task control across evaluation episodes (see Table~\ref{tab:r_stability}). 

Notably, CAIF's performance is much lower as compared to both Sp-AIF and SDRM. We hypothesize that CAIF's information noise contrastive objective might be unstable and its performance varies greatly with the mini-batch size. Typically, for a contrastive objective (among all pairs within a batch) to have a meaningful learning signal, the batch size generally needs to be quite large. However, in order to facilitate fair comparison, we apply the batch size of $8$ for all training instances. Regarding V-JEPA's low performance compared to other agents, we speculate that this joint-embedding architecture, which leverages latent-space (temporal) prediction, is susceptible to low data availability. Specifically, since V-JEPA is trained from scratch, the only data source comes from the agent itself (which might easily produce a skewed distribution of data) and not a large pre-trained collection data points; this results in V-JEPA's ability to optimize in a more resource-constrained setting.

\begin{table}[!t]
\centering
\caption{Episodic and mean normalized (norm.) return on DMC (mean $\pm$ std over trials). Best in bold,
second underlined. Higher is better.}
\label{tab:spaif_variants_score}
\begin{tabular}{lccc}
\toprule
Task & Sp-AIF (ours) & Sp-AIF w/o rate band & Sp-AIF w/ online target \\
\midrule
Finger Spin & \textbf{857.0 $\pm$ 25.2} & 604.7 $\pm$ 215.8 & \underline{795.5 $\pm$ 213.2} \\
Hopper Hop & \textbf{228.4 $\pm$ 7.9} & 145.9 $\pm$ 45.5 & \underline{148.8 $\pm$ 47.3} \\
Quadruped Run & \underline{378.1 $\pm$ 88.3} & 136.4 $\pm$ 10.2 & \textbf{401.3 $\pm$ 50.8} \\
Walker Walk & \underline{552.6 $\pm$ 56.9} & \textbf{600.2 $\pm$ 41.4} & 348.3 $\pm$ 102.4 \\
Walker Run & \textbf{221.8 $\pm$ 24.4} & \underline{202.7 $\pm$ 54.6} & 142.1 $\pm$ 5.9 \\
Cheetah Run & \underline{205.1 $\pm$ 36.9} & 182.8 $\pm$ 49.3 & \textbf{231.1 $\pm$ 39.9} \\
\midrule
Mean (norm.) & \textbf{0.67} & 0.49 & \underline{0.57} \\
\hline 
\end{tabular}
\end{table}

\begin{figure}[h]
\centering
\includegraphics[width=\linewidth]{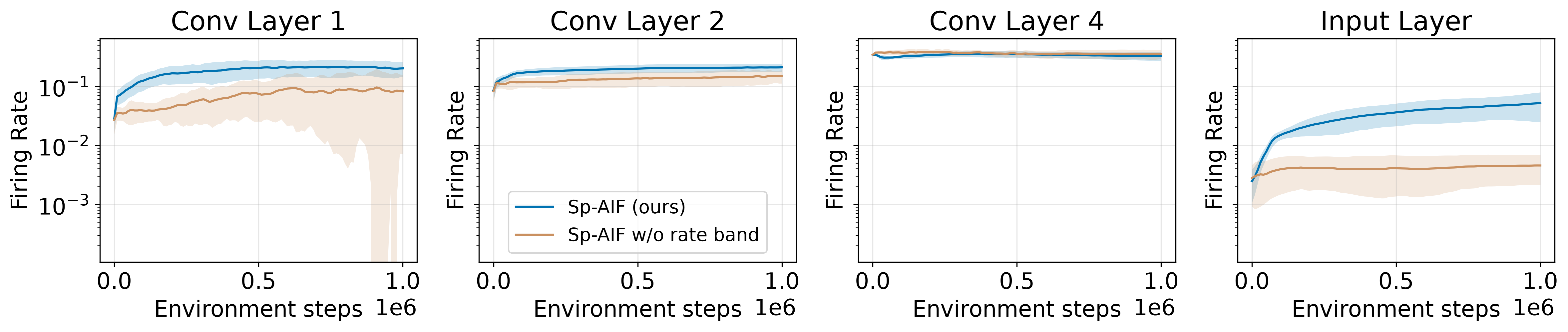}%
\caption{Each agent's encoder spike firing rate across layer $1$, $2$, $4$, and the input LIF encoding layer across training environmental time steps.}
\label{fig:spaif_variants_encoder_layer_rates}
\end{figure}

\begin{figure}[h]
\centering
\includegraphics[width=\linewidth]{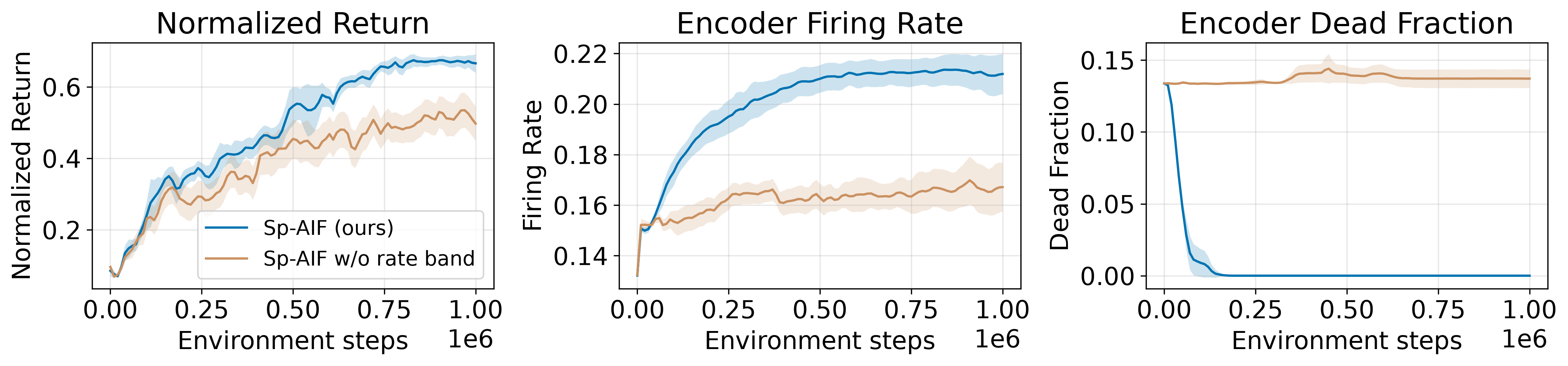}%
\caption{Comparison between agents regarding normalized return, average encoder firing rate, and encoder dead neuron fraction through training environmental time steps.}
\label{fig:spaif_variants_mechanism}
\end{figure}

\subsection{Effect of the Spiking Rate Band Objective}
\label{sec:results-rate-band}

We investigate the effect of the proposed spiking regularization on our model by comparing to the performance of an Sp-AIF variant without the spiking rate band objective. Concretely, we measure the episodic cumulative reward (return) of each agent in each task (see Table~\ref{tab:spaif_variants_score}). We also compare their average firing rate across layers, their average normalized return, and the encoder's ``dead neuron'' fraction through time (i.e., training environmental time steps). In particular, let the batch size be $B$, batch environmental time steps be $T$, encoder module be labeled as $\mathcal{E} = \{ \mathcal{E}^l \}_{l=0}^L$, with $L$ denoting the number of layers in the encoder $\mathcal{E}$, dimension $D^\mathcal{E} = \{ D^{\mathcal{E}^l} \}_{l=0}^{L}$ ($\mathcal{E}^0$ is the input encoding layer), and $s^l \in \{ 0, 1 \}^{D^{\mathcal{E}^l}}$ is the spike vector produced from the (encoding) layer $\mathcal{E}^l$. We compute the layer-wise firing rate $FR^l$, average firing rate $FR$, and average dead (neuron) fraction $DF$ as follows:
\begin{equation}
\begin{aligned}
    FR^l &= \frac{1}{D^{\mathcal{E}^l}} \sum_{i=0}^{D^{\mathcal{E}^l}} \left[ \frac{1}{B \times T} \sum_{j = 1}^{B \times T} { s^l_{i,j} } \right]; \quad &&FR = \frac{1}{L} \sum_{l=0}^{L} FR^l \\
    DF^l &= \frac{1}{D^{\mathcal{E}^l}} \sum_{i=0}^{D^{\mathcal{E}^l}} \left[ \frac{1}{B \times T} \sum_{j = 1}^{B \times T} { \bigl[ s^l_{i,j} < 0.001 \bigr] } \right]; \quad &&DF = \frac{1}{L} \sum_{l=0}^{L} DF^l
\end{aligned}
\end{equation}
where $i, j$ is the ordered unit number within each layer $l$ and the ordered spike vector within each mini-batch element across time, respectively. The equations can be understood as, averaged over the batch and time dimension first, then averaged over the layer dimension. Finally, the final encoder statistic is calculated by averaging all layers' statistics (unweighted).

\begin{figure}[!t]
\centering
\includegraphics[width=\linewidth]{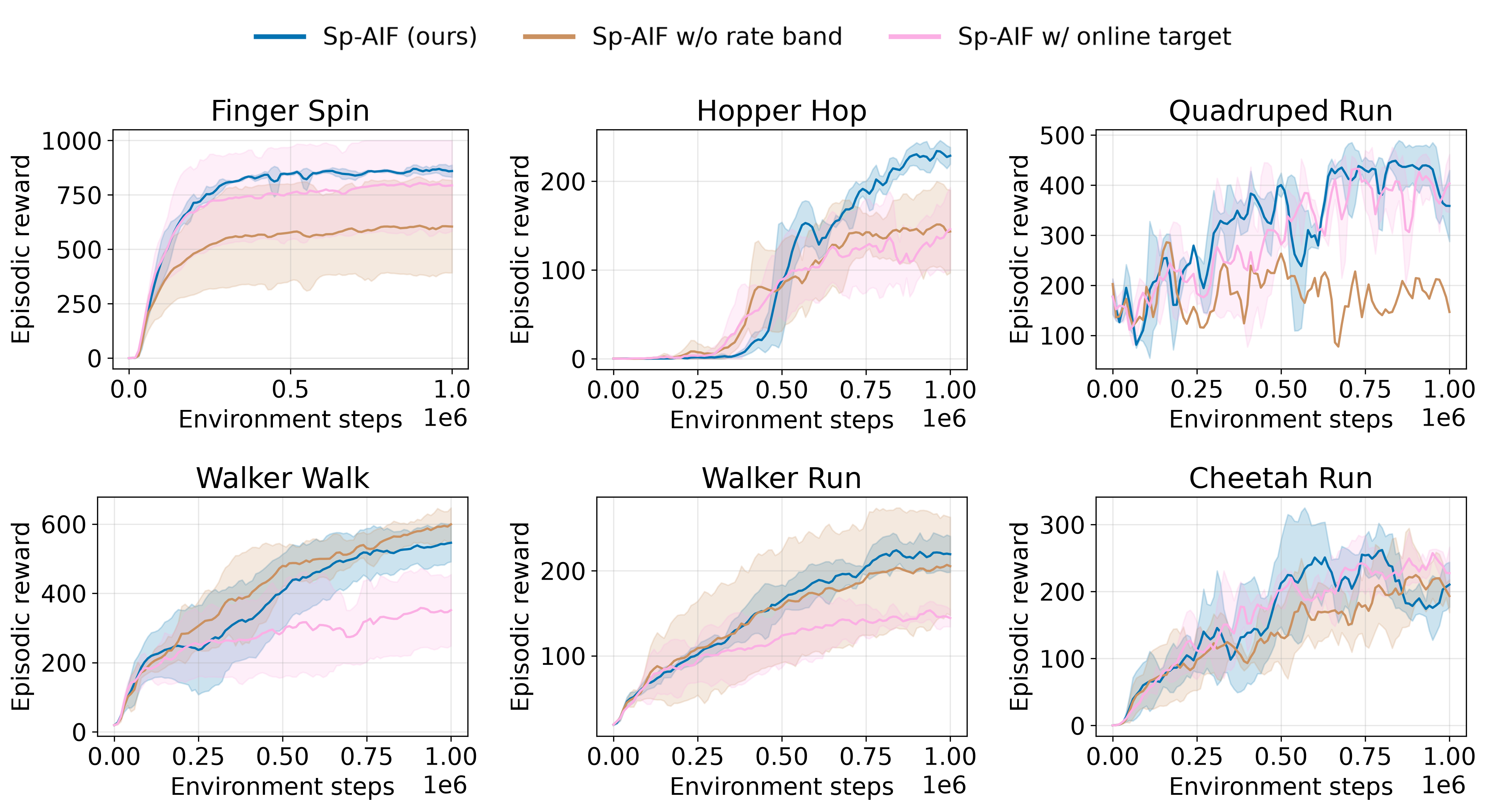}%
\caption{Episodic reward curve across environmental time steps of all Sp-AIF variants in each task. The metric is reported in mean (solid line) $\pm$ std (shaded region).}
\label{fig:spaif_variants_per_task}
\end{figure}

In general, with spike regularization, specifically with respect to our proposed spiking rate band enforcement objective, the spiking rate keeps higher than the variant without this regularization, while maintaining a value around $0.1$ to $0.5$ for each layer (see Figure~\ref{fig:spaif_variants_encoder_layer_rates}). The input layer of Sp-AIF has a firing rate of around $0.1$ while the same metric for Sp-AIF, without the rate band objective, is around $0.01$. We remark that, by using this spike regularizer, we reduce the dead neuron fraction from $0.15$ to nearly $0$ (see Figure~\ref{fig:spaif_variants_mechanism}); this means that neural representational capacity is more effectively utilized under spike-regularized, band enforcement. The corresponding mean normalized return of Sp-AIF largely outperforms that of the Sp-AIF without the rate band (see Figure~\ref{fig:spaif_variants_mechanism} and Table~\ref{tab:spaif_variants_score}). When each task's performance is analyzed (Figure~\ref{fig:spaif_variants_per_task}), we observe that Sp-AIF outperforms the non-rate-band variant across most tasks.

\subsection{Effect of the Joint-Embedding Target}
\label{sec:results-joint-embedding}

Since Sp-AIF learns representations based on a slow-feature analysis \cite{barlow1961possible,wiskott2002slow}, Barlow-style objective (with an additional exponential moving average encoder serving as the target), we next wanted  to investigate how much performance changes when this component is absent/removed, forcing the Sp-AIF models to only use the online encoder for target values. Therefore, we further compare performance results between our main Sp-AIF agent and the corresponding variant -- the target encoder ablated -- where membrane potential targets come from the online encoder (see Table~\ref{tab:spaif_variants_score} and Figure~\ref{fig:spaif_variants_per_task}).

In general, Table~\ref{tab:spaif_variants_score} shows that Sp-AIF outperforms the online target variant with respect to mean normalized return, across tasks. Task-wise, full Sp-AIF outperforms the online target (ablated) variant on Finger Spin, Hopper Hop, Walker Walk, and Walker Run ($4$ out of $6$ tasks). Experimentally, we conclude that this better performance stems from the numerical stability of the fixed target encoder (which is only updated through an exponential moving average); this is especially useful when mapping a projected vector from a spike train to a membrane potential target.

\begin{table}[!t]
\centering
\small % or \footnotesize
\setlength{\tabcolsep}{6pt} % default is 6pt
\caption{Comparison of different efficiency metrics across agents. Metrics include: footprint (in MB), dense synaptic operations (in millions), effective multiple-accumulates (MACs, in millions), and accumulates (ACs, in millions), estimated energy (in $\mu J$ per control step), and average firing rate. Best in \textbf{bold}, second $\underline{underlined}$.}
\label{tab:neurobench}
\begin{tabular}{lcccccc}
\toprule
Agent & Footprint & Dense SynOps & Eff. MACs & Eff. ACs & Est. energy & Firing rate \\
\midrule
Sp-AIF (ours) & \underline{6.90} & 544.8 & \textbf{0.08 $\pm$ 0.00} & 100.7 $\pm$ 16.9 & \underline{91.0 $\pm$ 15.2} & \underline{0.249 $\pm$ 0.013} \\
SDRM & \underline{6.90} & 544.8 & \textbf{0.08 $\pm$ 0.00} & 65.2 $\pm$ 20.1 & \textbf{59.1 $\pm$ 18.1} & \textbf{0.248 $\pm$ 0.014} \\
CAIF & \textbf{6.88} & \underline{282.5} & 251.37 $\pm$ 0.08 & 0.0 & 1156.3 $\pm$ 0.4 & -- \\
V-JEPA & 8.19 & \textbf{226.5} & \underline{226.54 $\pm$ 0.00} & 0.0 & 1042.1 $\pm$ 0.0 & -- \\
Dreamer & 6.88 & 282.5 & 251.37 $\pm$ 0.10 & 0.0 & 1156.3 $\pm$ 0.4 & -- \\
\hline 
\end{tabular}
\end{table}

\begin{figure}[!t]
\centering
\includegraphics[width=0.6\linewidth]{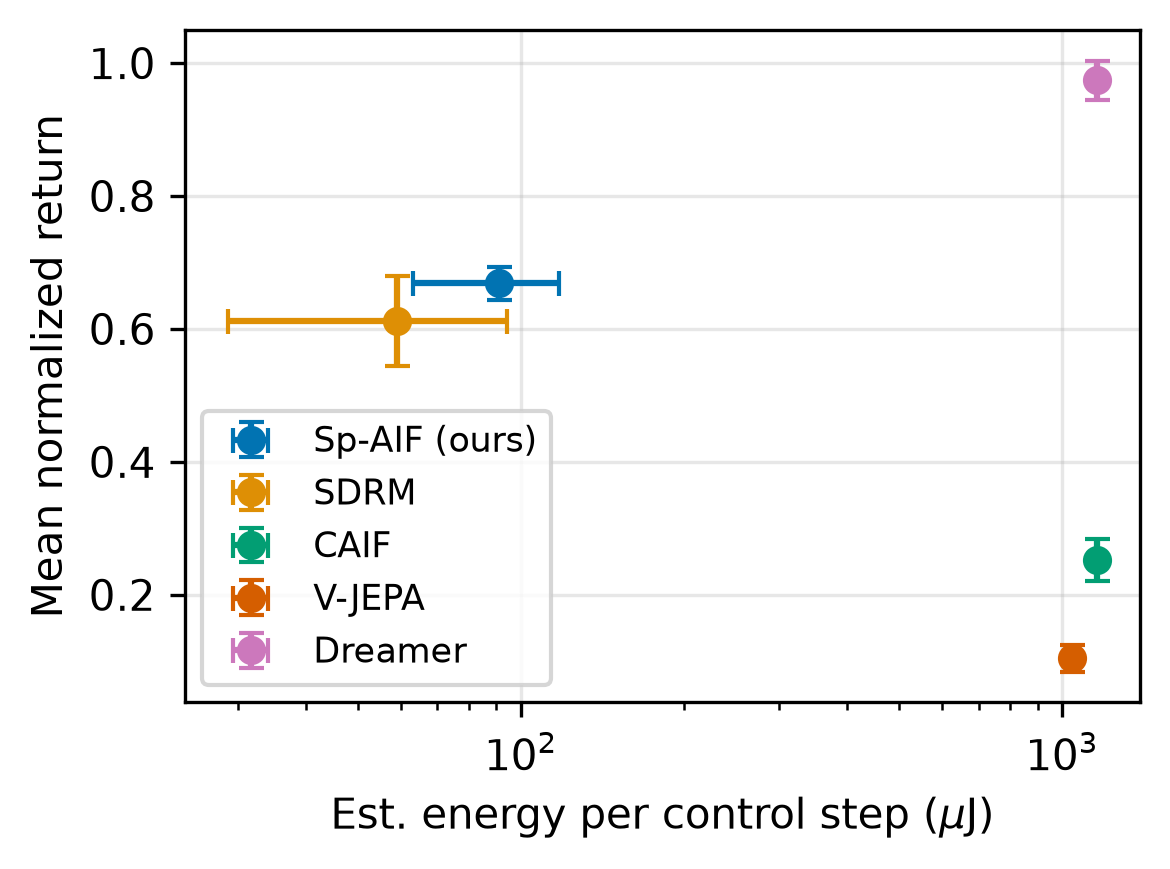}%
\caption{Pareto frontier with mean normalized return against estimated energy per control step (in $\mu J$). The $x$-axis is plotted on a logarithmic scale.}
\label{fig:pareto}
\end{figure}

\subsection{Energy Efficiency Analysis}
\label{sec:results-energy-analysis}

Motivated by the Neurobench~\cite{Yik2025NeuroBench} benchmark, we design and measure efficiency metrics to best represent the practicality of spike-based agents. Particularly, we measure the following metrics for each agent: 
\textbf{1)} footprint in Megabytes (MB); 
\textbf{2)} dense (all matrix multiplication as if the $0$s are not skipped) synaptic operation (SynOps) usage, measured in millions; 
\textbf{3)} effective (matrix multiplications as if all $0$s are skipped) multiply-accumulates (MACs) and accumulates (ACs), measured in millions; 
\textbf{4)} estimated energy per control step measured in $\mu J$; and, finally, 
\textbf{5)} the firing rate $FR$ of the whole model calculated with the same formula in Section \ref{sec:results-rate-band}. 
The estimated energy is computed as if our model is run in a $45$nm complementary metal–oxide–semiconductor (CMOS) for $32$-bit operating point~\cite{horowitz20141, Zhou2023Spikformer}. Dense SynOps, effective MACs, and effective ACs calculations are directly performed as per the Neurobench research effort (we refer readers to \cite{Yik2025NeuroBench} for calculation/estimation details).

In general, because of their ability to compute sparse matrix multiplication, SNNs can outperform dense neural networks in terms of total power consumption. In Table~\ref{tab:neurobench}, our implemented spiking agents (SDRM and Sp-AIF) yield significantly lower estimated energy per control step. With respect to effective MACs, SNNs yield very low scores as compared to non-spiking agents since most operations are accumulates. Note that the effective MACs of spiking agents is very small because most of the non-zero values with a matrix multiply is from pixel values in the observation space; their standard deviation is very small ($\pm 0.00$) and thus negligible. Moreover, in our own SNN implementations, we assume each LIF has, on average, $2$ discrete steps for each operation, thus each forward pass is computed twice. This is the reason why spiking agents' dense SynOps is nearly doubled compared to that of non-spiking agents. In Figure~\ref{fig:pareto}, the graph shows a log-scale estimated energy in the $x$-axis, with non-spiking agents yielding around $10$-$20$ times greater consumption than the spiking agents, with lower performance (except Dreamer~\cite{Hafner2025DreamerV3}). Our proposed agent Sp-AIF expends $\approx 30 \mu J$ more, compared to the SDRM, in exchange for a gain/increase in generalization/performance (i.e., higher mean on $x$-axis) and (R-)stability (i.e., lower variance on both $x$- and $y$-axes).

\section{Discussion}
\label{sec:discussion}

\paragraph{Encoder-Only, Joint-Embedding Spiking World Modeling. }
Reconstruction has been the default/de-facto learning signal when it comes to training world models~\cite{Hafner2025DreamerV3} and, notably, modern-day existing spiking world models popularly  inherit this design~\cite{Sun2025SpikingWM}. Instead of relying on reconstruction of observations in sensory input (pixel) space, encoder-only world models instead depend on the alignment of different kinds of latents (that encode different aspects of information within an environment) in order acquire (distributed) representations of data. Despite some of the promise that has been demonstrated in recent self-supervised machine learning efforts \cite{Assran2025VJEPA2WM,Garrido2025PhysicsWorldModelVJEPA}, this setup/formulation has not been widely/well-studied in the field of spiking networks and neuromorphics. Our results show that our generalization of active inference -- spiking (encoder-only) active inference -- works for more neuromorphic-oriented, encoder-only world modeling in support of cognitive-control and RL; our Sp-AIF reaches $0.67$ mean normalized return, higher than all other encoder-only agents and with lower (theoretical/estimated) resource consumption.

\paragraph{Spike Regularization for More Stable Spiking Networks. }
In SNNs, if the membrane potential of a particular unit always stays below the firing threshold, this neuron will never spike (i.e., it is a labeled a ``dead neuron''), becoming trivial (and non-contributing) at inference time. Furthermore, when a neuronal unit does not have an opportunity to spike, it will never receive a surrogate gradient / learning signal. As experimented in this work, a unit-wise spiking regularization effectively resolves this issue by encouraging each particular neuron to spike more often, across time, while still keeping the firing rate within a healthy, reasonable range (thus still preserving the sparse computational benefit of SNN design).

\paragraph{Stable Membrane Potential Target from Joint-Embeddings. }
Joint-embedding methods generally require a fixed (cloned/lagged) version of a particular encoding network, as these target models are typically used to infer target latent vectors (to drive the predictive/invariance terms of self-supervised representation objectives). The weights/parameters of the fixed target network are updated once in a while, using different methods such as exponential moving averaging. The idea of this formulation is to prevent the online network from trivially following its own latent in training~\cite{Grill2020BYOL}, leading to degenerate representational cases, such as representation or dimensional collapse. This idea has been widely applied in the reinforcement learning and soft actor-critic literature~\cite{Haarnoja2018SAC, Haarnoja2018SACAPP}. In this work, we show that this concept applies to the membrane potential of representational SNN models as well. We furthermore demonstrate that replacing the joint-embedding module with the online target reduces the generalization/performance and makes training ultimately less stable and consistent (see Table~\ref{tab:spaif_variants_score}).

\paragraph{Limitations. }
\label{sec:limitations}
There are several limitations in this work worth explicilty pointing out. Firstly, we have not investigated full spiking vector codes to serve as targets that drive the learning signal or the Barlow-style self-supervised objectives. Currently, the performance gain of the redundancy objective in Sp-AIF mainly comes from mapping the projected vector(s) to the fixed membrane potential target(s), and not spiking target codes. Secondly, our energy/resource consumption is currently an estimated/approximate one. It is specifically only estimated based on the effective MACs and ACs, weighted by the estimated energy consumption of a benchmark $45$nm chip. Next, all spiking agents run on a fixed $2$ time-step clock, which doubles the computation everywhere (because of our assumption). Note that we did not evaluate shorter or longer clock times for the LIF spike neuron models implemented for this study. Finally, the performance of all of our spiking agents is still (currently) outperformed by the non-spiking, dense Dreamer. Future work will investigate further generalizations of our Sp-AIF that close this generalization gap in cognitive/RL control.

\paragraph{Future Work and Directions. }
\label{sec:future_work}
Regarding future effort, one should consider replacing the surrogate gradient-based credit assignment with more biologically-plausible learning objectives such as spike-timing-dependent plasticity (STDP)~\cite{markram2011history,Diehl2015STDP}, eligibility-prop~\cite{Bellec2020eprop}, and contrastive-signal-dependent plasticity (CSDP) \cite{ororbia2024contrastive} to avoid costly surrogate backpropagation through time schemes. Future work should further consider porting and instantiating SNN agents, such as our Sp-AIF formulations, onto actual neuromorphic hardware in order to physically measure actual performance and energy/resource efficiency of each algorithm. A long-term goal would be to demonstrate that more biologically-plausible, local learning schemes (e.g., reward-modulated STDP and Hebbian formats) can facilitate the adaptation of an Sp-AIF, free energy-based agent structures for not only self-supervised representation learning but also reinforcement learning for (neuro)robotic control.

\section{Conclusion}
\label{sec:conclusion}

% motivation and method
In this study, we introduce spiking encoder-only active inference (Sp-AIF), a framework in which an agent learns a world model jointly with a control policy, fully based on spiking neuronal circuits (composed of leaky integrate-and-fire units). Our Sp-AIF agent learns a world model from a redundancy-reduction objective, within a joint-embedding architecture; thus, the learning signal comes from aligning latent representation vectors instead of directly generating or reconstructing pixels. Additionally, we propose a spike regularization method that improves the unit-wise spiking behavior across layers. Finally, we train our Sp-AIF policy to minimize an expected free energy; here, our agent learns to balance between exploration and exploitation. 
Future work will explore generalizing our spiking cognitive-control framework to leverage more biologically-plausible forms of credit assignment (beyond surrogate backpropagation of errors), such as spike-timing-dependent plasticity \cite{markram2011history} and related self-supervised forms of plasticity \cite{ororbia2024contrastive} for neuromorphic control models.

% Talk about results in general
In general, our experimental results show that the proposed Sp-AIF achieves highest average normalized return as compared to other spiking variant or encoder-only agents (referenced by Dreamer). Sp-AIF agent also requires about $10$ times less energy than other non-spiking agents. 
Our empirical investigation of Sp-AIF variants, e.g., without the propose rate band objective, further demonstrates that agents without this spike regularization method achieve lower performance. Similarly, Sp-AIF generally scores higher in terms of average cumulative rewards when compared to the variants with only online targets (and no target encodings).

% \section*{Author Contributions}

% \noindent
% Viet Dung Nguyen: Writing -- original draft, Writing -- review \& editing, Conceptualization, Formal analysis, Investigation, Methodology, Resources, Software, Validation, Visualization.
% \noindent
% Alexander Ororbia: Writing -- review \& editing, Conceptualization, Methodology, Validation, Supervision, Project administration, Funding acquisition.

% Viet: endignore
%TC:endignore

% \section*{Funding}
% Details of all funding sources should be provided, including grant numbers if applicable. Please ensure to add all necessary funding information, as after publication this is no longer possible.
% \textcolor{red}{VN: WRITEME!}

\section*{Acknowledgments}
This research was funded in whole, or in part, by the National Science Foundation (NSF) under grant no.\ $2618151$ and the Cisco Research Gift Award \#$26224$.

% ======= VIET: END OF MANUSCRIPT HERE ===========

\bibliographystyle{IEEEtran}
\bibliography{IEEEabrv, main}

\end{document}